\documentclass[10pt,twocolumn,letterpaper]{article}

\usepackage[pagenumbers]{cvpr} % Version with page numbers.
\usepackage{booktabs}
\usepackage{colortbl}
\usepackage{float}
\definecolor{oursrow}{rgb}{0.88,0.96,0.99}
\usepackage{microtype}
\usepackage{multirow}
\usepackage{array}
\usepackage{tabularx}
\usepackage{tikz}
\usetikzlibrary{arrows.meta,positioning,calc,fit}
\graphicspath{{img/}}

\newcommand{\method}{PlanSimArt\xspace}

\usepackage{booktabs}
\usepackage{xcolor}
\usepackage{colortbl}

\definecolor{oursblue}{RGB}{232,245,253}
\definecolor{cvprblue}{rgb}{0.21,0.49,0.74}
\usepackage[pagebackref,breaklinks,colorlinks,allcolors=cvprblue]{hyperref}

\def\confName{CVPR}
\def\confYear{2027}

\title{PlanSimArt: Image-Grounded Structural Planning with a Multimodal Large Language Model for Simulation-Ready Articulated Asset Generation}

\author{
Xiaoye Wang$^{\clubsuit, \spadesuit}$\footnotemark \quad 
Yang Miao$^{\diamondsuit}$ \quad 
Runyi Yang$^{\spadesuit}$ \quad 
Letian Shi$^{\spadesuit}$ \quad 
Deheng Zhang$^{\spadesuit}$ \\
Lei Sun$^{\spadesuit,\dagger}$ \quad
Luc Van Gool$^{\spadesuit}$ \quad
Danda Pani Paudel$^{\spadesuit}$\\
$^{\clubsuit}$National University of Singapore\quad
$^{\spadesuit}$INSAIT, Sofia University ``St. Kliment Ohridski''\\
$^{\diamondsuit}$The University of Hong Kong\quad
$^{\dagger}$Corresponding author\\
}

\begin{document}
\twocolumn[{%
\renewcommand{\twocolumn}[1][]{#1}% Keep the title and teaser in one full-width block.
\maketitle
\begin{minipage}{\textwidth}
\centering
\captionsetup{hypcap=false} % This caption is outside a floating figure.
\includegraphics[width=\linewidth]{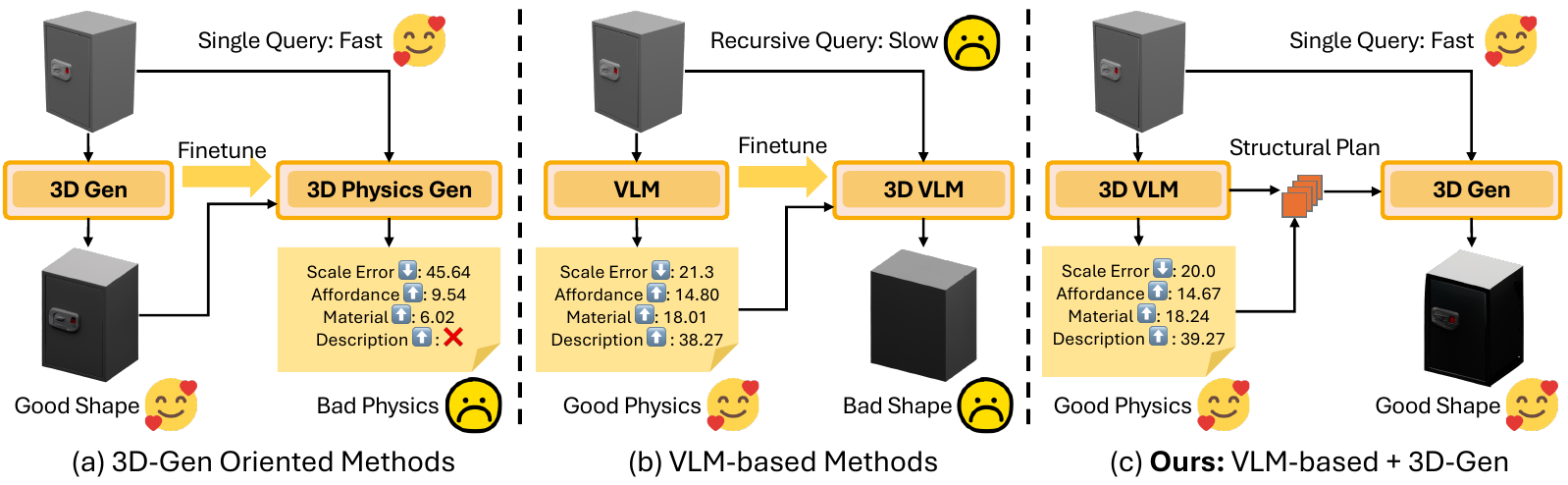}
\captionof{figure}{
(a) 3D-generation-oriented methods preserve shape fidelity but struggle with physical-attribute prediction.
(b) VLM-based methods predict good physical attributes but
can sacrifice geometric fidelity and require recursive queries.
(c) Our method first predicts an explicit structural plan with physical
attributes using a VLM. The plan and its VLM context then
condition parallel, image-grounded geometry decoding, preserving both
physical-attribute prediction and geometric fidelity without recursive
queries.}
\label{fig:teaser}
\end{minipage}
\vspace{0.5em}
}]

% Title footnote
\begingroup
\renewcommand{\thefootnote}{\fnsymbol{footnote}}
\footnotetext[1]{Work done while Xiaoye was a Graduate Research Fellow at INSAIT.}
\endgroup

\begin{abstract}
Simulation-ready articulated assets require more than visible surfaces: part decomposition, kinematic structure, and physical properties must all be inferred from a single partial view. We observe that an object’s structure can be specified far more coarsely than its geometry, and propose PlanSimArt, which first plans an articulated object and then decodes its geometry under that plan. A multimodal large language model produces an explicit structural plan, comprising part semantics, 3D part layouts, image-space part grounding, joint parameters, and physical attributes. 
A query-based decoder aggregates contextual representations from the full multimodal conversation with dense image features, enabling parallel prediction of whole-object geometry codes.
Since an accurate plan can become a shortcut that allows the geometry decoder to bypass visual evidence, we introduce structural-context corruption during training and supervise decoded shapes with input silhouettes, keeping geometry grounded in visual evidence. The planned layout and decoded shape then condition part synthesis and kinematic assembly, yielding assets directly exportable to URDF and MJCF. On 1,310 objects from PhysXNet and PhysX-Mobility, PlanSimArt achieves the best geometric fidelity and 3D part-layout accuracy among existing methods while remaining competitive in physical-attribute prediction, with roughly 5\(\times\) less training compute and a 20\(\times\) faster structured-prediction stage than the strongest prior approach. Its image-space grounding further enables a fully automatic pipeline with negligible loss in quality, and the generated assets support robotic manipulation in reconstructed scenes.
\end{abstract}

\vspace{-2em}
\section{Introduction}
\label{sec:introduction}
\vspace{-1em}
Recent progress in single-image 3D generation has made it possible to recover detailed geometry and appearance from ordinary photographs~\citep{hong2023lrm,xiang2024structured}. However, turning these
assets into objects that are ready for simulation requires more than geometric reconstruction. An articulated asset must specify its constituent
parts, spatial arrangement, the joints that govern their motion,
and the physical attributes associated with each component. Recent methods extend 3D generation toward part decomposition, articulation, and physical-attribute prediction~\citep{yang2025omnipart,le2024articulate,cao2025physx3d,cao2025physx}. 
As illustrated in Fig.~\ref{fig:teaser}(a,b), existing approaches follow two complementary directions. 3D-generation-oriented methods build on learned geometric representations, while VLM-based methods predict structured semantic and physical information. These approaches offer complementary strengths: the geometric
priors of 3D generators and the structured semantic and physical
prediction of VLMs. However, integrating these capabilities into a unified framework remains a key challenge.

Our motivation stems from the observation that an object's structure can be described more coarsely than its geometry. A cabinet, for example, can be described
by its frame, doors, and hinge relationships before specifying the precise surfaces of its components. Human vision provides a related
motivation: global organization can take precedence over local
features~\citep{navon1977forest}, while structural theories of object
recognition describe shapes through components and their spatial
relations~\citep{marr1978representation,biederman1987recognition}. For articulated generation, this suggests separating what an object consists of and how its parts are organized from the detailed geometry of those parts. The former provides a structural plan, while the latter should remain grounded in the input image.

We introduce PlanSimArt, which combines VLM-based structural and physical prediction with image-conditioned 3D generation, as illustrated in Fig.~\ref{fig:teaser}(c). Given a single image, a multimodal language model predicts an explicit structural plan containing part semantics, 3D bounding boxes, 2D visible part grounding, kinematic parameters, and physical attributes. These predictions provide coarse spatial and functional guidance for a query-based geometry decoder, which integrates contextual representations from the full multimodal conversation with dense image features to predict whole-object geometry codes in parallel. The resulting occupancy and part layouts then guide a pretrained part generator~\citep{yang2025omnipart} to synthesize detailed part geometry and appearance, followed by kinematic assembly.

Structural guidance can nevertheless become a shortcut, allowing the geometry decoder to rely on the predicted context while ignoring visual evidence. Our initial analyses reveal this behavior. To maintain image grounding, we combine dense visual conditioning with training-time regularization. A frozen DINOv3 encoder~\citep{simeoni2025dinov3} extracts image features, which are aggregated with the VLM's contextual representations by a Q-Former-style decoder~\cite{li2023blip}. We further corrupt the structured context during training while preserving the input image and target geometry, reducing reliance on potentially inaccurate textual layouts. Silhouette supervision provides an additional geometric constraint by penalizing disagreement between the projection of decoded occupancy and the input foreground mask. Together, these mechanisms encourage the decoder to use structural predictions as coarse guidance while recovering instance-specific geometry from visual evidence. Controlled comparisons on PhysXNet~\cite{cao2025physx3d} and PhysX-Mobility~\cite{cao2025physx} demonstrate improved geometric fidelity while maintaining competitive physical-attribute prediction.
Our contributions are summarized as
follows:
\begin{itemize}

    \item We introduce \method, a single-image framework that explicitly predicts structured semantic, spatial, kinematic, and physical information for simulation-ready articulated asset generation.

    \item We develop a full-context-conditioned parallel geometry decoder that combines multimodal language representations with image-aligned visual features, enabling efficient geometry generation under explicit structural guidance.

    \item We introduce structural-context corruption and silhouette supervision to encourage image-grounded geometry generation, reducing reliance on potentially inaccurate textual layouts.

    \item Extensive experiments demonstrate that \method achieves the best geometric fidelity and 3D part-layout accuracy among existing methods, while remaining competitive in physical-attribute prediction. Our approach also requires substantially less training compute, enables faster structured prediction, and exhibits favorable scaling with increased training compute and data.

\end{itemize}

\vspace{-0.5em}
\section{Related Work}
\vspace{-0.5em}
\label{sec:related_work}

\subsection{3D Object Generation}
\vspace{-0.5em}

Native 3D generative models synthesize geometry and appearance through
latent diffusion, flow matching, or autoregressive prediction. Latent
diffusion and flow models include 3DShape2VecSet~\citep{zhang2023shape2vecset},
Michelangelo~\citep{zhao2023michelangelo}, CLAY~\citep{zhang2024clay},
TRELLIS~\citep{xiang2024structured, xiang2026native},
TripoSG~\citep{li2025triposg}, and Hunyuan3D~2.0~\citep{zhao2025hunyuan3d2},
while MeshGPT~\citep{siddiqui2024meshgpt} and
ShapeLLM-Omni~\citep{ye2025shapellm} generate 3D content autoregressively.
These methods focus on holistic geometry and appearance, without jointly
modeling the functional parts, kinematic structures, and physical attributes
required for articulated assets. Building on ShapeLLM-Omni, \method further predicts part layouts, kinematics, and physical attributes, using the resulting context to guide parallel coarse geometry decoding.

\begin{table*}[t]
\definecolor{rwgreen}{RGB}{42,112,38}
\definecolor{rwred}{RGB}{181,43,38}
\definecolor{rwshade}{RGB}{246,241,249}
\newcommand{\rwYes}{\textcolor{rwgreen}{$\checkmark$}}
\newcommand{\rwNo}{\textcolor{rwred}{$\times$}}
\centering
\begingroup
\scriptsize
\setlength{\tabcolsep}{4pt}
\renewcommand{\arraystretch}{1.25}
\resizebox{\textwidth}{!}{%
\begin{tabular}{@{}l*{8}{c}>{\columncolor{rwshade}}c@{}}
\toprule
Capability
& ShapeLLM-Omni
& OmniPart
& URDFormer
& Articulate-Anything
& URDF-Anything+
& PAct
& PhysX-3D
& PhysX-Anything
& \textbf{\method{} (ours)} \\
\midrule
Photorealistic
& \rwYes & \rwYes & \rwNo & \rwNo & \rwNo
& \rwYes & \rwYes & \rwYes & \rwYes \\
Shape generation
& \rwYes & \rwYes & \rwNo & \rwNo & \rwYes
& \rwYes & \rwYes & \rwYes & \rwYes \\
Part modeling
& \rwNo & \rwYes & \rwYes & \rwYes & \rwYes
& \rwYes & \rwNo & \rwYes & \rwYes \\
Articulation
& \rwNo & \rwNo & \rwYes & \rwYes & \rwYes
& \rwYes & \rwNo & \rwYes & \rwYes \\
Physical attributes
& \rwNo & \rwNo & \rwNo & \rwNo & \rwNo
& \rwNo & \rwYes & \rwYes & \rwYes \\
Spatial layout
& \rwNo & \rwYes & \rwNo & \rwNo & \rwNo
& \rwNo & \rwNo & \rwNo & \rwYes \\
Part grounding
& \rwNo & \rwNo & \rwNo & \rwNo & \rwNo
& \rwNo & \rwNo & \rwNo & \rwYes \\
\bottomrule
\end{tabular}%
}
\endgroup
\caption{\textbf{Capability comparison with representative methods.}
Checks \rwYes~and crosses \rwNo~indicate supported and unsupported capabilities
in the compared core pipelines, respectively.}
\label{tab:related_capabilities}
\end{table*}

\subsection{Part-Aware and Articulated 3D Modeling}
Part-aware modeling enables generation beyond monolithic geometry.
PartNet~\citep{mo2019partnet} provides hierarchical part annotations, and SAPIEN~\citep{xiang2020sapien} introduces articulated PartNet-Mobility assets and simulation support.
PartCrafter~\citep{lin2025partcrafter} jointly generates part meshes for a specified part count using compositional latents, while PartPacker~\citep{tang2025partpacker} represents parts through dual volume packing.
OmniPart~\citep{yang2025omnipart} combines part-box planning with joint geometry and appearance synthesis.
For articulated modeling, Articulate-Anything~\citep{le2024articulate} predicts articulation through VLM-generated programs and visual feedback. Sketch2Arti~\citep{Yang2026Sketch2Arti} infers movable parts and motion parameters from sketch-annotated CAD models.
LAM~\citep{gao2026lam} and Articraft~\citep{zhou2026articraft} explore agentic program synthesis for procedural generation of articulated assets.
PAct~\citep{liu2026pact} generates parts from images and masks and estimates joints from denoising features, while PWM-ArtGen~\citep{zheng2026pwm} jointly models part-level visual dynamics and kinematic parameters.
Beyond part decomposition and articulation, \method predicts material attributes and explicit spatial layouts to guide downstream synthesis.
We retain frozen OmniPart for detailed meshes, placing our contribution in image-grounded semantic, spatial, and physical prediction rather than a new part-mesh backbone.

\subsection{Physical 3D Generation}

Physical 3D generation addresses both geometric compatibility and physical parameterization.
PhysComp~\citep{guo2024physcomp} optimizes geometry under prescribed materials and equilibrium constraints, while PhyCAGE~\citep{yan2024phycage} reduces interpenetration through simulation-guided optimization.
DSO~\citep{li2025dso} aligns generators with stability feedback; LLM-to-Phy3D~\citep{wong2025llm} optimizes prompts using visual and fluid-dynamics evaluations.
PhysX-3D~\citep{cao2025physx3d} introduces PhysXNet and coupled geometry--physics latent generation, whereas PhysX-Anything~\citep{cao2025physx} autoregressively predicts physical descriptions and part-wise voxels before geometric refinement.
Our distinction is not joint geometry--physics modeling alone, which these methods already address.
Instead, \method separates structured prediction from coarse geometry decoding, predicting whole-object codes in parallel rather than through iterative flow sampling or autoregressive geometry generation.
Structural-context corruption further encourages visual grounding.
Table~\ref{tab:related_capabilities} summarizes the task-level capabilities of representative methods.

\section{Method}
\label{sec:method}

\begin{figure*}[ht]
    \centering
    \includegraphics[width=0.95\linewidth]{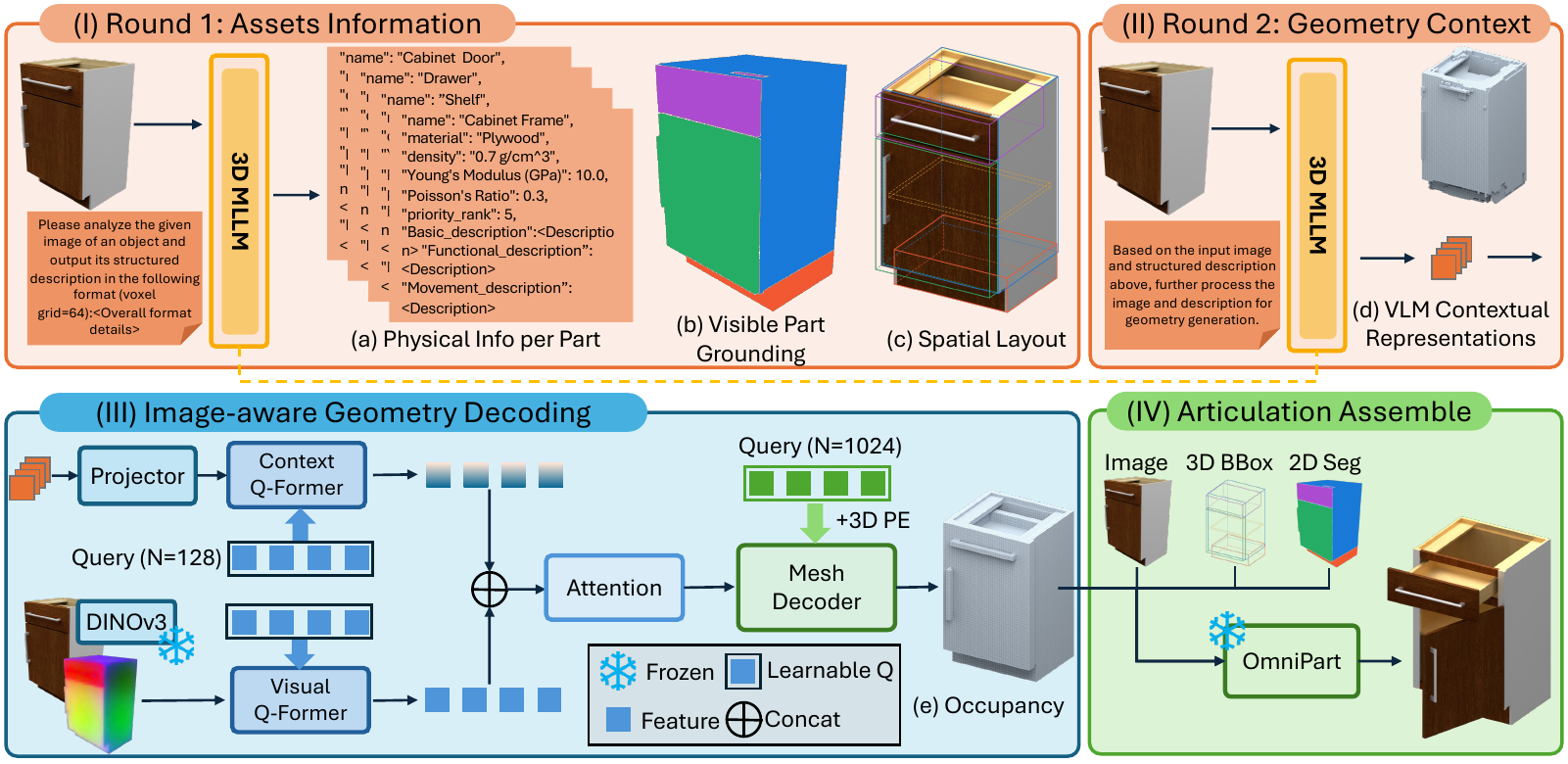}
    \caption{Overview of \method. 
    We query the 3D MLLM twice. 
    (I) Round 1 predicts a structured object description, 
    including part semantics, physical attributes, visible-part bounding boxes, and spatial layouts. 
    (II) Round 2 processes the full multimodal context to obtain geometry-related VLM contextual representations. 
    (III) Query-based decoders aggregate VLM contextual
    representations and DINOv3 image features for parallel
    geometry decoding.
    (IV) The predicted occupancy, 3D part boxes, input image, and part masks condition a frozen OmniPart generator to synthesize articulated assets. 
    }
    \label{fig:overview}
\end{figure*}

As shown in Fig.~\ref{fig:overview}, \method queries a VLM twice: 
first to predict an explicit structural plan comprising part semantics, spatial layouts, visible-part grounding, articulation, and physical attributes, and then to obtain contextual representations for geometry decoding (\cref{sec:method:object}). A query-based decoder integrates these VLM representations with image features to predict whole-object geometry codes in parallel (\cref{sec:method:decoding}). Structural-context corruption and silhouette supervision encourage visual grounding during training (\cref{sec:method:grounding}). The decoded occupancy, predicted 3D boxes, input image, and visible-part masks condition a frozen OmniPart generator~\citep{yang2025omnipart} to synthesize textured part meshes, which are assembled according to the predicted kinematic structure to form the final articulated asset (\cref{sec:method:assemble}).

\subsection{Structured Object Representation}
\label{sec:method:object}
Given an image $I$, we predict a structured object description
\begin{equation}
    S = \left(d, \{(s_i, b_i, v_i, a_i)\}_{i=1}^{P}, \mathcal{G}\right),
    \label{eq:object_representation}
\end{equation}
where $d$ denotes object dimensions, and each of the $P$ parts has
a semantic label $s_i$, a 3D bounding box $b_i$, a visible 2D
bounding box $v_i$, and physical attributes $a_i$.
These attributes include material, density, Young's modulus,
Poisson's ratio, and affordance priority.
The kinematic graph $\mathcal{G}$ specifies part grouping and
hierarchy, motion types, joint axes or pivots, and motion limits.
The 3D boxes provide a coarse part layout in a shared canonical
frame, while $d$ specifies absolute scale.

Following PhysX-Anything~\citep{cao2025physx}, we serialize $S$ as structured text. A VLM initialized from ShapeLLM-Omni~\citep{ye2025shapellm} first predicts $S$ autoregressively. We then issue a second geometry-generation query conditioned on the input image and the predicted structured description. For geometry decoding, we extract the final-layer hidden states of the resulting full multimodal conversation, providing contextual representations that encode the preceding visual and structured context.

\subsection{Parallel Geometry Decoding}
\label{sec:method:decoding}
\paragraph{Multimodal conditioning.}
We extract the final-layer hidden states of the full multimodal conversation sequence and project them into the conditioning space of a Q-Former-style decoder. Learned contextual conditioning queries cross-attend to these projected representations to aggregate semantic and structural context into a fixed-length representation. In parallel, a separate set of image queries aggregates patch-level features from the DINOv3 encoder. A fusion layer integrates the VLM-derived conditioning tokens with the aggregated visual features, combining high-level object understanding with image-aligned visual evidence.
\vspace{-1em}
\paragraph{Parallel code prediction.}
A geometry transformer decodes $N$ learned geometry queries by cross-attending to the fused conditioning tokens. Each query combines a learned embedding with positional embeddings of its three spatial indices, following the pretrained tokenizer's layout. The queries predict all geometry codes in parallel. Each output is projected to $u_j \in \mathbb{R}^{C}$ and matched against the frozen VQ-VAE codebook $E = \{e_k\}_{k=1}^{K}$:
\begin{equation}
    p_j(k) = \operatorname{softmax}_k
    \left(
        \frac{\langle u_j, e_k \rangle}
        {\tau \|u_j\|_2 \|e_k\|_2}
    \right),
    ~
    \hat{z}_j = \arg\max_k p_j(k),
    \label{eq:geometry_codes}
\end{equation}
where $C$ is the embedding dimension and $\tau$ is a temperature.
The frozen VQ-VAE decoder $D$ maps the selected code embeddings
to whole-object occupancy logits, whose positive entries define
the predicted occupied support $\hat{V}$.\\
\textbf{Geometry supervision.}
Given reference code indices $z_j^\star$, we supervise both code
classification and embedding regression:
\begin{equation}
    \mathcal{L}_{\mathrm{code}}
    = -\frac{1}{N}\sum_{j=1}^{N}\log p_j(z_j^\star),
    ~
    \mathcal{L}_{\mathrm{emb}}
    = \frac{1}{NC}\sum_{j=1}^{N}
    \|u_j - e_{z_j^\star}\|_2^2.
    \label{eq:geometry_losses}
\end{equation}
These losses update the geometry decoder and the VLM through the extracted contextual representations, while the VQ-VAE codebook and occupancy decoder remain frozen.

\begin{table*}[htbp]
    \centering
    \vspace{-1em}
    \footnotesize
    \setlength{\tabcolsep}{3.2pt}
    \resizebox{\textwidth}{!}{
    \begin{tabular}{@{}lccc|ccccc@{}}
        \toprule
        & \multicolumn{3}{c|}{\textbf{Geometry}}
        & \multicolumn{5}{c}{\textbf{Physical \& Articulation Attributes}}\\
        \cmidrule(lr){2-4}
        \cmidrule(lr){5-9}
        \textbf{Method}
        & F-score$\uparrow$
        & CD$\downarrow$
        & PSNR$\uparrow$
        & Abs. Scale$\downarrow$
        & Material$\uparrow$
        & Affordance$\uparrow$
        & Kinematics (VLM)$\uparrow$
        & Description$\uparrow$\\
        \midrule

        URDFormer
        & 14.66 & 347.99 & 7.57
        & -- & -- & -- & 0.19 & --\\

        URDF-Anything+
        & 25.51 & 290.84 & --
        & -- & -- & -- & 0.41 & --\\

        Articulate-Anything
        & 32.35 & 236.38 & 12.20
        & -- & -- & -- & 0.44 & --\\

        PAct (SAM3 masks)
        & 77.85 & 74.69 & 15.01
        & -- & -- & -- & 0.64 & --\\

        PAct
        & 80.65 & 68.49 & \textbf{15.24}
        & -- & -- & -- & \textbf{0.72} & --\\

        PhysX-Anything
        & 72.67
        & 82.08
        & 15.10
        & 9.91
        & 12.47
        & 13.73
        & 0.70
        & \textbf{17.26}\\
        \midrule

        \method{} (SAM3 masks)
        & 82.83
        & \textbf{55.72}
        & 14.99
        & \textbf{8.74}
        & \textbf{12.66}
        & \textbf{13.80}
        & 0.66
        & 16.53\\

        \textbf{\method}
        & \textbf{82.84}
        & 55.78
        & 14.99
        & \textbf{8.74}
        & 12.65
        & \textbf{13.80}
        & \textbf{0.72}
        & 16.53\\

        \bottomrule
    \end{tabular}}
        \vspace{-1em}
    \caption{
    Quantitative comparison with existing 
    methods on the full 1,310-object benchmark.
    }    \label{tab:main_results}
\end{table*}

\subsection{Visual Grounding During Training}
\label{sec:method:grounding}
We combine structural-context corruption with silhouette supervision
to reduce reliance on textual layouts and encourage geometry
prediction from visual evidence.
\vspace{-1.5em}
\paragraph{Structural-context corruption.}
Part boxes provide a coarse spatial plan, but can allow geometry
prediction to bypass visual evidence. We corrupt the structured
description $S$ through two complementary operations. Specifically, \emph{Bounding-box corruption} perturbs 3D box coordinates,
drops individual box entries, and occasionally applies global
scaling and translation to the layout.
\emph{Field masking} independently masks object names, categories,
dimensions, part descriptions, visible-image boxes, and grouping
information. Both operations preserve field headers and the
surrounding serialization.
The corrupted description $\tilde{S}$ conditions the second VLM query, from which the final-layer contextual representations are extracted for geometry decoding. The image and geometry target remain unchanged, encouraging geometry prediction from visual evidence when textual guidance is unreliable.
We mix clean and corrupted contexts during
training and exclude corrupted values and masked spans from
$\mathcal{L}_{\mathrm{LM}}$, retaining supervision on unmodified
response tokens. Corruption is disabled at inference.\\
% \paragraph{Silhouette supervision.}
\textbf{Silhouette supervision.}
We supervise decoded occupancy against the input foreground mask.
A straight-through estimator preserves hard code selection while
passing gradients through the predicted embeddings:
$
    z_j^{\mathrm{ST}}
    = \tilde{u}_j
    + \operatorname{sg}\left(e_{\hat{z}_j} - \tilde{u}_j\right),
    \label{eq:straight_through}
$
where $\operatorname{sg}$ stops gradients and $\tilde{u}_j$ rescales
$u_j$ toward the selected code's norm with a bounded gain.
We obtain occupancy probabilities $o = \sigma(D(z^{\mathrm{ST}}))$ and project
them along the known training camera rays as
$\hat{m}_p = \max_{t \in \mathcal{T}_p} o(r_p(t))$, where $\mathcal{T}_p$
contains samples along ray $r_p$ and $o(r_p(t))$ is trilinearly interpolated.
The projection is supervised by the ground-truth silhouette $m^\star$ with
weighted binary cross-entropy and Dice losses:
\begin{equation}
\mathcal{L}_{\mathrm{sil}}
  = \mathcal{L}_{\mathrm{WBCE}}(\hat{m}, m^\star)
  + \mathcal{L}_{\mathrm{Dice}}(\hat{m}, m^\star).
\end{equation}
For this supervision, we recompute the geometry decoder with detached VLM
states, so silhouette gradients update only the geometry decoder.\\
\textbf{Training objective.}
The overall objective is
\begin{equation}
    \mathcal{L}
    = \mathcal{L}_{\mathrm{LM}}
    + \mathcal{L}_{\mathrm{code}}
    + \lambda_{\mathrm{emb}}\mathcal{L}_{\mathrm{emb}}
    + \lambda_{\mathrm{sil}}\mathcal{L}_{\mathrm{sil}},
    \label{eq:training_objective}
\end{equation}
where $\mathcal{L}_{\mathrm{LM}}$ is cross-entropy over
response tokens, and $\lambda_{\mathrm{emb}}$ and
$\lambda_{\mathrm{sil}}$ weight the auxiliary losses.

\subsection{Part Synthesis and Articulated Assembly}
\label{sec:method:assemble}
\paragraph{Part synthesis.}
A frozen OmniPart generator~\citep{yang2025omnipart} takes the
input image $I$, predicted occupancy $\hat{V}$, part boxes
$\{b_i\}$, and visible-part masks $M$ to jointly synthesize
textured part meshes in a shared object frame.
The boxes define part slots by selecting occupied coordinates
within each region, while the masks provide decomposition cues
without requiring one-to-one correspondence with the boxes.
Our automatic pipeline obtains these masks by prompting SAM3~\cite{carion2025sam3segmentconcepts}
with the predicted image-space boxes $\{v_i\}$.
The main evaluation uses ground-truth masks for controlled comparisons. \\
% \paragraph{Articulated assembly.}
\textbf{Articulated assembly.}
We assemble the generated parts according to the predicted
kinematic graph $\mathcal{G}$. A deterministic exporter writes
URDF and MJCF descriptions with the meshes and predicted joint
parameters. For MJCF, the predicted dimensions $d$ determine
global scale, and part densities are assigned to the corresponding
meshes. The remaining semantic and physical attributes are
retained in the structured description $S$.

\providecommand{\ResultTBD}{\textcolor{blue}{\textsc{tbd}}}
\providecommand{\InputTBC}{\textcolor{blue}{\textsc{tbc}}}

\section{Experiments}
\label{sec:experiments}

\begin{figure*}[htbp]
    \centering
    \vspace{-1em}
    \includegraphics[width=0.95\linewidth]{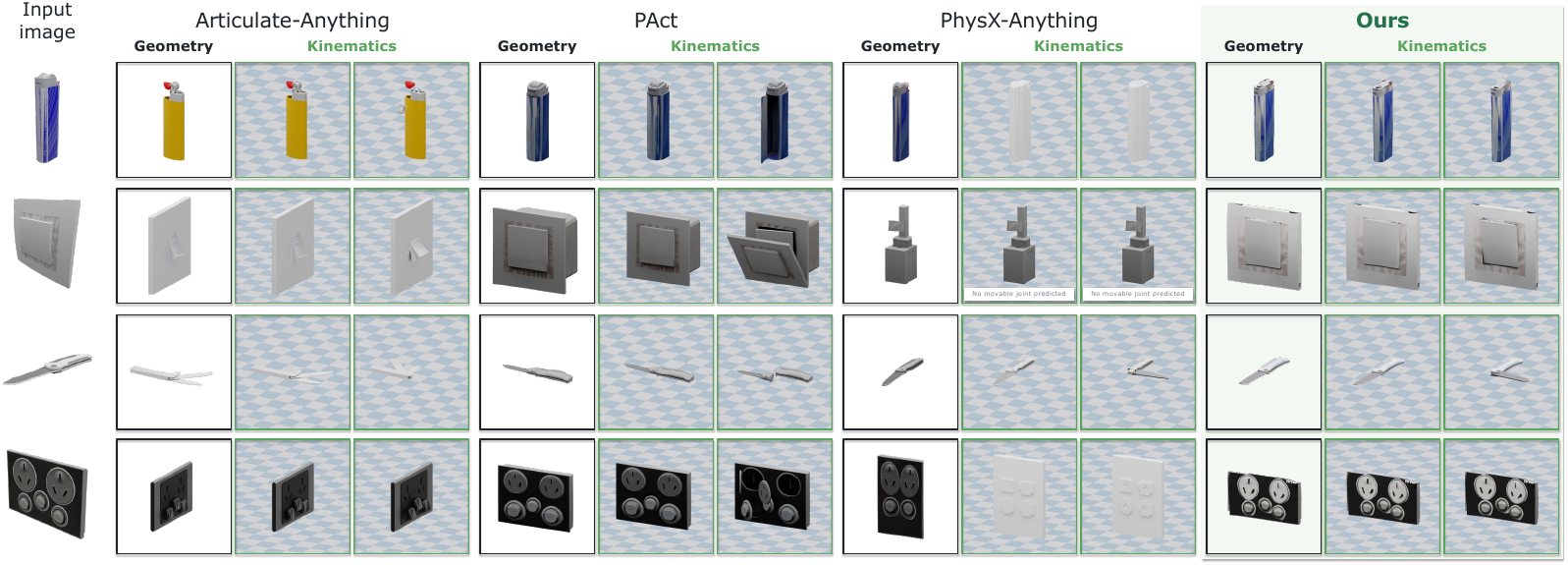}
    \caption{Qualitative Results of Asset Generation and Articulation Generation.}
    \label{fig:main_qualitative}
\end{figure*}

\vspace{-0.3em}
\subsection{Experimental Setup}
\label{sec:exp:setup}
\vspace{-0.5em}
\paragraph{Datasets and splits.}
We follow the PhysX-Anything data construction and train on the filtered
PhysXNet and Mobility training sets. After object-level filtering, the
training set contains 31,412 objects and 25 rendered views per object,
yielding 785,300 image--object pairs. We remove objects containing more than
50 parts or an excessively long structured response, and use a unified
64-grid convention for coarse geometry, part boxes, and articulation
parameters. The main benchmark contains 955 PhysXNet objects and 355 Mobility objects, totaling 1,310 objects. A fixed stratified subset of 435 objects, containing 317 PhysXNet and 118 Mobility objects, is used for scaling studies and  ablations. \\
% \paragraph{Implementation details.}
\textbf{Implementation details.}
We initialize the VLM from ShapeLLM-7B-omni~\citep{ye2025shapellm} and
fine-tune the language backbone and multi-modal projector with full-parameter updates. 
The VLM learning rate is $10^{-5}$, while the geometry decoder uses $3\times10^{-5}$. Training uses four H200 GPUs with an effective batch size of 32, 500 warm-up steps, and cosine decay to $0.1$ of the peak learning rate.
We train the model for five epochs, with DINOv3 image encoder, and official OmniPart checkpoint frozen. All result-bearing evaluations use textured final meshes. \\
\textbf{Baselines and inference inputs.}
We compare with
PhysX-Anything~\citep{cao2025physx}, PAct~\citep{liu2026pact}, Articulate-Anything~\citep{le2024articulate},
URDF-Anything+~\citep{wu2026urdf}, and URDFormer~\citep{chen2024urdformer}.
We reproduce PhysX-Anything using our training split before evaluation while for the rest methods we retain their released pretrained models and
official inference pipelines. For comparison, we follow the evaluation setting and provide
ground-truth 2D part masks to the downstream part-generation stage, consistent
with OmniPart, PAct and PhysX-Anything. We additionally evaluate a fully automatic variant of \method, where the visible part masks required by OmniPart are obtained from
our predicted 2D part boxes using SAM3.

\subsection{Evaluation Metrics}
\label{sec:exp:metrics}

\paragraph{Geometry and physical attributes.}
Following prior work, we evaluate geometry using F-score, Chamfer distance
(CD), and novel-view RGB PSNR. Physical properties are evaluated with
absolute-scale error and PSNR on rendered material, affordance, and
description maps. We additionally report the VLM-based kinematic score from
the PhysX-Anything protocol to measure articulated motion quality.\\
\textbf{Part-level spatial prediction.}
We evaluate 3D part layout using BBox IoU together with set-level
$F@\tau$ and Hungarian-matched $1{:}1\,F@\tau$. For 2D grounding, predicted
visible-part boxes are used to prompt SAM3, and the resulting masks are
evaluated with mask IoU and mask F-score.  Metric details and failure handling are in the supplementary material.

\subsection{Main Results}
\label{sec:exp:main}

\begin{figure*}[h]
    \centering
    \includegraphics[width=0.95\linewidth]{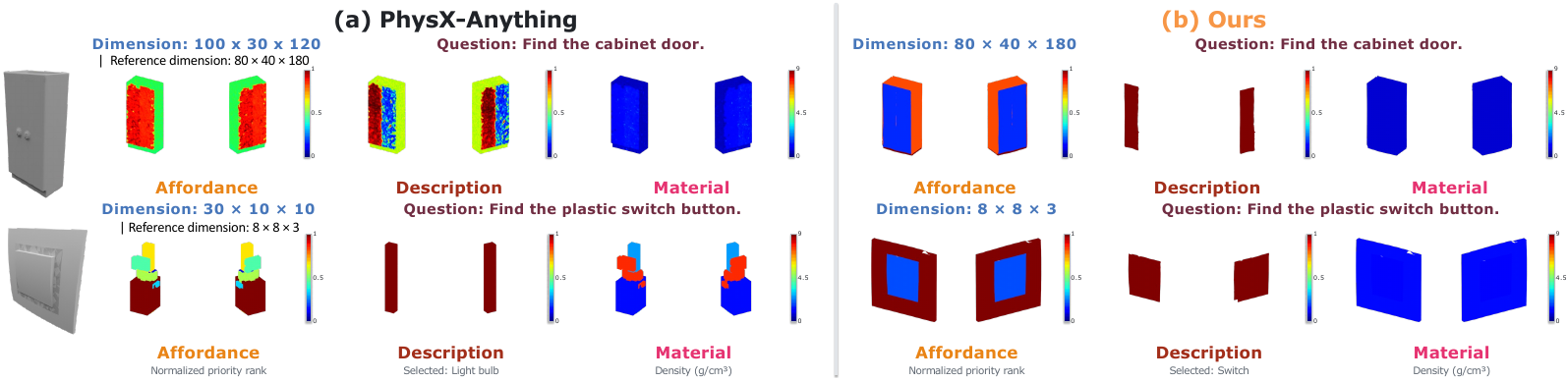}
    \caption{Qualitative results of physical attributes. Given a single real-world image as input, \method produces high-quality
 physical attributes across diverse object categories.}
    \label{fig:qualitative_physical}
\end{figure*}

\begin{table}[t]
    \centering
    \small
    \setlength{\tabcolsep}{3.2pt}
    \begin{tabular}{@{}lccc@{}}
        \toprule
        Metric
        & \begin{tabular}[c]{@{}c@{}}TRELLIS +\\PartField\end{tabular}
        & \begin{tabular}[c]{@{}c@{}}OmniPart\\BBoxGen\end{tabular}
        & \textbf{\method} \\
        \midrule
        BBox IoU$\uparrow$             & 21.538 & 24.446 & \textbf{34.161} \\ 
        $F@0.25\uparrow$               & 36.878 & 37.192 & \textbf{53.907} \\ 
        $F@0.50\uparrow$               & 16.609 & 19.976 & \textbf{34.268} \\ 
        $1{:}1\,F@0.25\uparrow$        & 30.938 & 33.172 & \textbf{52.016} \\ 
        $1{:}1\,F@0.50\uparrow$        & 14.883 & 18.517 & \textbf{33.700} \\ 
        \bottomrule
    \end{tabular}
    \caption{
    3D part-layout prediction on the full 1,310-object test set.
    }
    \label{tab:layout_prediction}
\end{table}

\paragraph{Comparison with prior methods.}
\Cref{tab:main_results} reports the primary comparison on the
1,310-object benchmark. The table follows the PhysX-Anything metric family so
that geometry, physical attributes, and articulation are evaluated under a
common protocol. Detailed results on PhysXNet and Mobility are provided in the supplementary material.

As shown in \cref{tab:main_results}, \method achieves the strongest geometry
reconstruction performance among the compared articulated and physics-aware
simulation-ready asset generation methods, while remaining competitive in
appearance, physical-attribute and kinematic prediction. This indicates that our
formulation effectively improves geometric fidelity while preserving the
strong physical reasoning capability of VLM.  Qualitative
comparisons are shown in \cref{fig:main_qualitative,fig:qualitative_physical}.

Since the part-synthesis stage requires visible-part segmentation as
conditioning, we additionally evaluate a fully automatic setting in which
ground-truth masks are replaced by masks obtained from our Round~1 2D
visible-part grounding and SAM3. We similarly evaluate PAct with automatically
generated masks. As shown in \cref{tab:main_results}, \method is highly robust
to this replacement: geometry and physical-attribute performance remain
nearly unchanged, while most of the kinematic performance is retained. In
contrast, PAct exhibits a more pronounced degradation in geometry. This demonstrates both the robustness of our part-synthesis
pipeline to imperfect mask conditioning and the effectiveness of our 2D
visible-part grounding for fully automatic asset generation.

\vspace{-1em}
\paragraph{3D part layout prediction.}
A key role of VLM stage is to recover the spatial layout of articulated parts
before detailed part geometry is synthesized. We evaluate
the predicted 3D part bounding boxes on the full 1,310-object test set.
We compare our Round~1 prediction with the bounding-box generation pipeline
used by OmniPart and a TRELLIS+PartField~\cite{liu2025partfield} baseline. Since the predicted and ground-truth parts form unordered sets, we report both permissive set-level matching metrics and stricter one-to-one matching metrics. 

As shown in \cref{tab:layout_prediction}, \method consistently achieves the
best performance across all 3D part-layout metrics. The improvement persists
under strict one-to-one matching, demonstrating that our model recovers both the spatial extent of object parts and their decomposition and relative arrangement.
This structured spatial prediction provides informative conditioning for downstream part synthesis.

\begin{figure*}[h]
    \centering

    \includegraphics[width=0.88\textwidth]{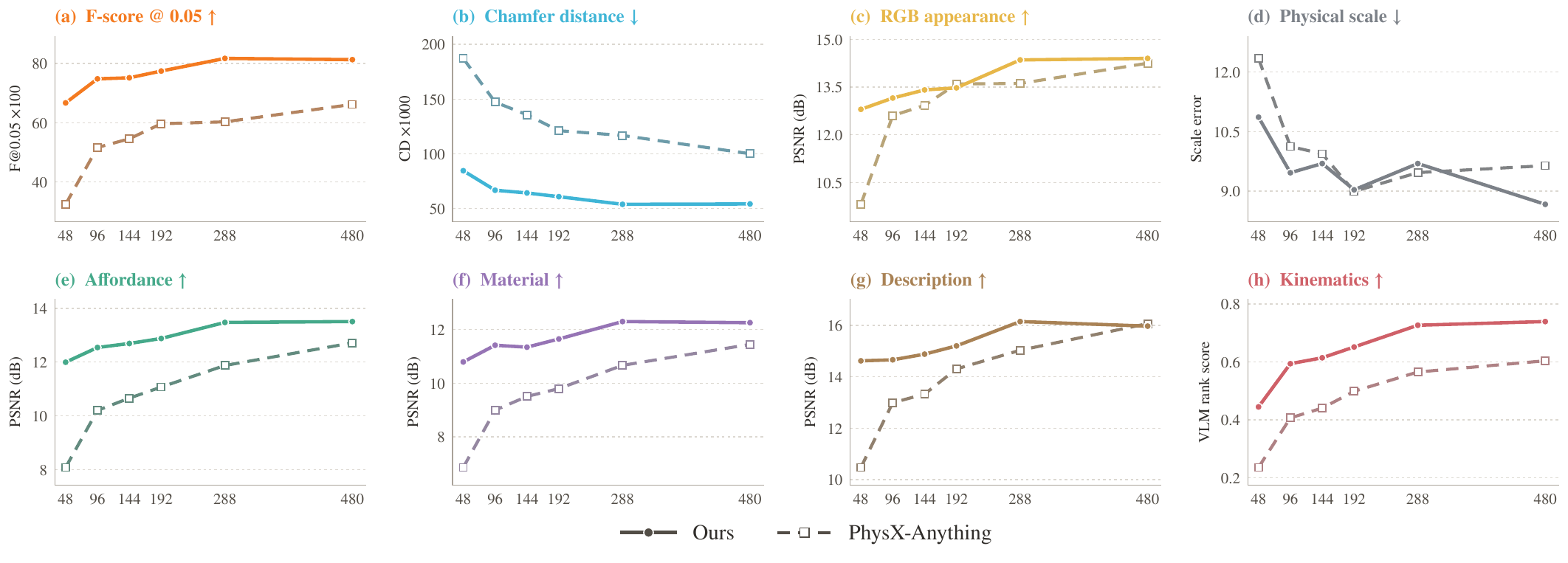}
    \vspace{-1em}
    \caption{
    \textbf{Training-compute scaling against PhysX-Anything.}
    \method consistently learns stronger
    geometric representations with increasing compute, while also exhibiting
    favorable scaling in appearance, physical attributes, and kinematics.}
    \vspace{-1em}
    \label{fig:compute_scaling}
\end{figure*}

\vspace{-1em}
\paragraph{2D part grounding.}
We further evaluate whether the visible-part boxes predicted by Round~1
provide reliable image-space grounding for downstream part segmentation.
We compare automatic SAM3 segmentation without spatial prompts, an oracle
setting using ground-truth part boxes, and our fully automatic setting using
visible-part boxes predicted by Round~1. 
As shown in \cref{tab:2d_grounding}, our predicted boxes substantially improve
part segmentation over prompt-free SAM3, recovering roughly $60\%$ of the
performance gap between direct segmentation and the oracle GT-box setting.
This demonstrates that Round~1 provides accurate image-space localization of
visible parts, enabling reliable mask generation for fully automatic
downstream part synthesis.

    \vspace{-0.3em}
\begin{table}[htbp]
  \centering
  \footnotesize
  \setlength{\tabcolsep}{3.2pt}
  \begin{tabular}{@{}lcc@{}}
    \toprule
    Setting & Mask IoU$\uparrow$ & Mask F-score$\uparrow$ \\
    \midrule
    SAM3 (prompt-free)  & 41.0 & 42.8 \\
    Ours boxes + SAM3   & \textbf{65.6} & \textbf{72.0} \\
    \midrule
    \textcolor{gray}{GT boxes + SAM3} & \textcolor{gray}{82.7} & \textcolor{gray}{91.1} \\
    \bottomrule
  \end{tabular}
    \caption{Evaluation of 2D part grounding. Round~1 boxes are used as
  SAM3 prompts. Gray: oracle upper bound with GT boxes.}
  \label{tab:2d_grounding}
\end{table}

\vspace{-1em}
\subsection{Efficiency and Scaling}
\noindent\textbf{Inference Efficiency.}
We compare inference latency with PhysX-Anything under the same hardware and output setting. Our VLM inference, including both rounds of interaction, takes only 7.08\,s, compared with 135.97\,s for PhysX-Anything, yielding nearly $20\times$ speedup. Despite a slower downstream OmniPart synthesis stage, our overall pipeline completes in 176.11\,s, compared with 211.86\,s, achieving a $1.2\times$ end-to-end speedup. This demonstrates that our approach substantially accelerates structured multimodal prediction while maintaining lower overall inference latency.
\begin{figure*}[htbp]
    \centering
    \vspace{-1em}
    \includegraphics[width=0.98\linewidth]{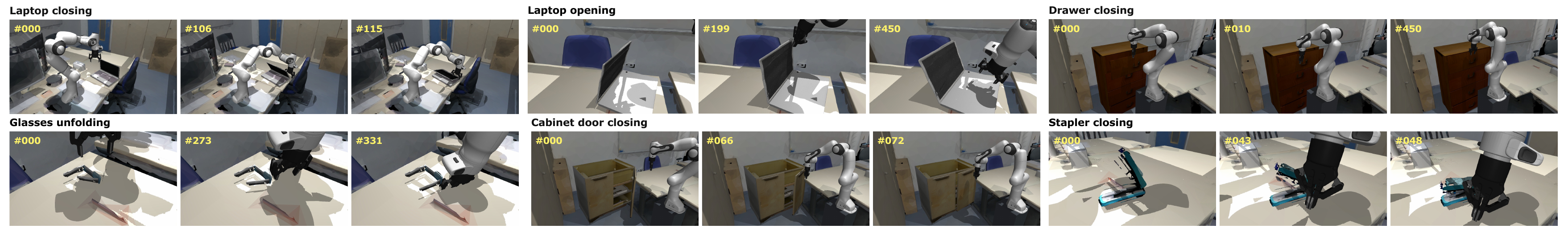}
    \caption{Robot manipulation demonstrations using articulated assets generated by PlanSimArt in reconstructed environments. The examples cover both rotational and translational articulation, illustrating that the generated geometry and kinematic structures support downstream object interaction.}
    \label{fig:qualitative_robots}
\end{figure*}
\begin{table*}[!t]
    \centering
    \small
    \setlength{\tabcolsep}{3.2pt}
    \resizebox{0.98\textwidth}{!}{
    \begin{tabular}{@{}lccc|ccccc@{}}
        \toprule
        & \multicolumn{3}{c|}{\textbf{Geometry}}
        & \multicolumn{5}{c}{\textbf{Physical \& Articulation Attributes}}\\
        \cmidrule(lr){2-4}\cmidrule(lr){5-9}
        Variant
        & F-score$\uparrow$
        & CD$\downarrow$
        & PSNR$\uparrow$
        & Abs. Scale$\downarrow$
        & Material$\uparrow$
        & Affordance$\uparrow$
        & Kinematics (VLM)$\uparrow$
        & Description$\uparrow$\\
        \midrule

        w/o Q-Former
        & 64.36
        & 79.72
        & 12.58
        & 9.28
        & 10.14
        & 11.23
        & 0.65
        & 13.10 \\

        w/o corruption
        & 68.23
        & 84.06
        & 12.23
        & 9.03
        & 10.39
        & 11.71
        & 0.47
        & 14.58 \\

        w/o silhouette loss
        & 73.35
        & 68.71
        & 12.91
        & 9.02
        & 11.29
        & 12.45
        & 0.62
        & 14.78 \\

        w/o VLM conditioning
        & 72.40
        & 69.25
        & 12.20
        & -- & -- & -- & -- & -- \\

        \textbf{Ours}
        & \textbf{82.95}
        & \textbf{56.23}
        & \textbf{14.92}
        & \textbf{8.73}
        & \textbf{12.66}
        & \textbf{13.81}
        & \textbf{0.74}
        & \textbf{16.52}\\

        \bottomrule
    \end{tabular}}    
    \caption{
Ablation of geometry decoding and visual-grounding components on 435 objects.
    }
    \label{tab:ablation_all}
\end{table*}

\begin{figure}[H]
    \centering
    \includegraphics[width=0.98\columnwidth]{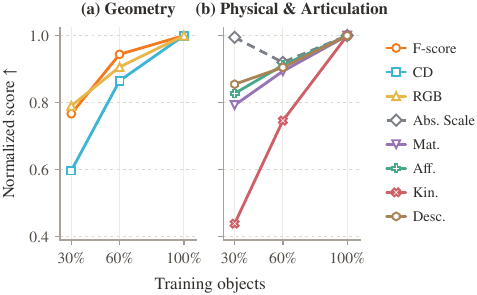}
    \caption{
    Data scaling on the fixed 435-object subset. (a) Geometry metrics and (b) physical and articulation metrics, normalized to their respective values at the 100\% training-data setting. Lower-is-better metrics use inverse ratios. 
    }
    \label{fig:data_scaling_lines}
\end{figure}

\vspace{-2.5em}
\paragraph{Scalability of Compute. }
We evaluate intermediate checkpoints at increasing training budgets of up to 480 H200-hours under a fixed evaluation protocol. As shown in \cref{fig:compute_scaling}, \method consistently improves with additional compute, with particularly strong gains in geometric reconstruction and continued improvements in appearance, physical attributes, and kinematics. Under matched compute budgets, \method achieves substantially better geometry reconstruction and generally competitive or better physical-attribute prediction than PhysX-Anything. Our full model is trained with approximately 600 H200-hours, compared with roughly 2,800 H200-hours for the reproduced PhysX-Anything checkpoint in \cref{tab:main_results}. These results indicate that the advantage of our formulation is not tied to a particular checkpoint: it learns substantially more efficiently and continues to benefit from additional training compute.
\vspace{-0.65em}
\paragraph{Scalability of Data.}
We further evaluate the effect of training-set size using nested subsets containing 30\%, 60\%, and 100\% of the available training objects. As shown in \cref{fig:data_scaling_lines}, geometric reconstruction consistently improves with more training data, while most physical and articulation metrics exhibit similar trends. The continued gains from 60\% to 100\% suggest that PlanSimArt has not saturated at the current data scale. Raw metric values are in Supplementary.

\subsection{Ablation Studies}
\label{sec:exp:ablations}

We ablate the key components of \method on the fixed 435-object subset, including the parallel Q-Former geometry decoder, structural-context corruption, and silhouette supervision. The \emph{w/o Q-Former} variant replaces parallel query-based decoding with autoregressive geometry generation from the VLM, while the other variants remove the corresponding grounding or conditioning components.

As shown in \cref{tab:ablation_all}, removing the Q-Former leads to a substantial drop in geometry fidelity, highlighting the effectiveness of our parallel query-based decoding design. Removing structural-context corruption also degrades geometry, kinematics, and physical prediction, supporting its role in reducing reliance on potentially inaccurate structural guidance. Silhouette supervision provides additional geometric improvements.

We further investigate the contribution of VLM conditioning by retaining the Q-Former decoder but removing its VLM context, using only DINOv3 image features (\emph{w/o VLM conditioning}). This variant performs substantially worse than the full model, demonstrating the complementary contribution of VLM-derived structural context beyond image features alone. Qualitative comparisons are provided in the supplementary material.

\vspace{-1em}
\paragraph{Simulation-ready Evidence.}
We use $\phi$-RIE~\citep{yang2026phirie} to integrate our generated assets into reconstructed environments for robot
interaction. Figure~\ref{fig:qualitative_robots} shows laptop
opening and closing, cabinet door and drawer closing, glasses
unfolding, and stapler closing. These examples involve both
rotational and translational part motion, providing qualitative
evidence that the generated geometry and kinematic structure
support articulated manipulation within a scene.
\section{Conclusion}
We presented \method, a single-image framework for simulation-ready articulated asset generation. By combining explicit structural planning with image-grounded parallel geometry decoding, \method generates detailed articulated assets with improved geometric fidelity and part-layout accuracy, while maintaining competitive physical and kinematic prediction. It also achieves substantially lower training compute and faster inference than PhysX-Anything. Robot interaction demonstrations further illustrate its applicability to articulated manipulation in reconstructed environments.
\section*{LLM Usage Statement}
We used Gemini 4 Argon (Google) for text editing, and Claude Opus 5.5
(Anthropic) and GPT Sol 6.1 (OpenAI) for grammar checking and coding
assistance. Gemini 4 Argon was additionally used as a VLM-based evaluator
for articulation quality. The authors designed the study, conducted the
experiments, verified all reported results, and take full responsibility
for the paper.

{
    \small
    \bibliographystyle{ieeenat_fullname}
    \bibliography{main}
}

\clearpage
\setcounter{section}{0}      
\setcounter{figure}{0}
\setcounter{table}{0}
\renewcommand{\thesection}{A\arabic{section}}
\renewcommand{\thesubsection}{A\arabic{section}.\arabic{subsection}}
\renewcommand{\thefigure}{A\arabic{figure}}
\renewcommand{\thetable}{A\arabic{table}}
\renewcommand{\theHsection}{A\arabic{section}} 
\renewcommand{\theHfigure}{A\arabic{figure}}
\renewcommand{\theHtable}{A\arabic{table}}

\maketitlesupplementary
The following appendices provide additional technical details and experimental results that support the main findings of this work. 

\section{More Implementation Details}
\paragraph{Geometry decoder.}
The geometry decoder predicts $N=1{,}024$ geometry codes using a frozen VQ-VAE codebook with $K=8{,}192$ entries of dimension $C=32$~\citep{ye2025shapellm}. The VLM conditioning decoder uses 128 learned queries to aggregate the projected hidden states of the full multimodal conversation, while a separate image aggregation decoder uses 64 queries to extract visual features from DINOv3~\cite{simeoni2025dinov3}. The conditioning and geometry decoders each contain four layers, while the image aggregation and multimodal fusion decoders each contain one layer. All decoder blocks use a hidden dimension of 1,024, 16 attention heads, a feed-forward dimension of 4,096, and GELU activations~\citep{hendrycks2023gaussianerrorlinearunits}. The fused conditioning tokens are used by 1,024 geometry queries with learned factorized positional embeddings along the three axes of a $16\times16\times4$ code layout. Geometry codes are predicted in parallel using cosine-similarity-based classification with a temperature of $\tau=0.07$. The frozen VQ-VAE decoder subsequently maps the predicted codes to occupancy logits on a $64^3$ grid.

\paragraph{Visual features and training configuration.}
  We extract image features from a frozen DINOv3 ViT-L/16 encoder
  at an input resolution of $224\times224$.
  Patch features from transformer blocks with zero-based indices
  4, 11, 17, and 23 are concatenated along the token dimension,
  retaining all $14\times14$ patches from each block.
  Training uses BF16 precision, a maximum sequence length of
  5,120 tokens, a per-GPU batch size of two, and four gradient
  accumulation steps.
  The VLM visual encoder, DINOv3 encoder, VQ-VAE codebook,
  and occupancy decoder remain frozen.

\paragraph{Structural-context corruption.}
  We quantize 3D bounding-box coordinates into 64 bins and
  visible-image bounding-box coordinates into 128 bins.
  Structural-context corruption is applied to 75\% of training
  examples. For bounding-box corruption, each 3D coordinate
  receives an independently sampled offset from
  $\{-4,-2,0,2,4\}$ bins.
  Individual box entries are dropped with probability 0.1,
  while retaining at least one box.
  For 5\% of corrupted examples, local jitter is replaced by
  a shared layout scaling factor sampled uniformly from
  $[0.6,1.5]$ and per-axis translations sampled from
  $\{-12,-10,-8,8,10,12\}$ bins.
  Coordinates are clipped to the valid range and box bounds
  are reordered when necessary.
  Within corrupted examples, each eligible field is independently
  masked with probability 0.3.
  The entire corrupted 3D bounding-box block and masked field
  contents are excluded from language-model supervision.
  
\paragraph{Silhouette supervision and inference.}
  We set $\lambda_{\mathrm{emb}}=\lambda_{\mathrm{sil}}=0.1$,
  with unit weights for language modeling and code classification.
  Silhouette supervision uses a $64\times64$ projection with
  160 uniformly spaced samples per camera ray.
  Reference alpha masks are downsampled by area averaging,
  preserving soft foreground values.
  Camera rays are transformed into the canonical occupancy frame
  using precomputed normalization transforms.
  At inference, geometry codes are selected by argmax, and positive occupancy
  logits define occupied voxels.
  OmniPart~\cite{yang2025omnipart} synthesis uses 25 sampling steps and a guidance scale of 7.5.

\paragraph{Trainable components.}
The training status of each component is summarized in Tab.~\ref{tab:trainable_components}. We fine-tune the VLM language backbone and multimodal projector, while keeping its visual encoder frozen. All query-based conditioning, image aggregation, fusion, and geometry decoding modules in the decoder are trainable. The DINOv3 encoder and pretrained VQ-VAE, including its codebook and occupancy decoder, remain frozen. The downstream OmniPart generator uses its official pretrained checkpoint without fine-tuning, while SAM3~\cite{carion2025sam3segmentconcepts} is used only for inference-time part segmentation.

\begin{table}[t]
    \centering
    \small
    \setlength{\tabcolsep}{5pt}
    \begin{tabular}{@{}lc@{}}
        \toprule
        \textbf{Component} & \textbf{Status} \\
        \midrule
        VLM language backbone & Trainable \\
        Multimodal projector & Trainable \\
        VLM visual encoder & Frozen \\
        Q-Former-style decoder & Trainable \\
        DINOv3 encoder & Frozen \\
        VQ-VAE codebook & Frozen \\
        VQ-VAE occupancy decoder & Frozen \\
        OmniPart generator & Frozen \\
        SAM3 & Inference-only \\
        \bottomrule
    \end{tabular}
    \caption{Training status of the components in PlanSimArt.}
    \label{tab:trainable_components}
\end{table}

\paragraph{Simulation configurations.}
We use MuJoCo 3.10.0~\cite{todorov2012mujoco} for rigid-body simulation, with a physics timestep of $1/600$~s and a control frequency of 15~Hz. The simulator uses the {implicitfast} integrator and Newton solver with 60 iterations. Contact friction and joint dynamics are configured separately from the predicted material attributes, with object-side friction set to $[1.2, 0.005, 0.0001]$, sliding and rotational joint damping set to 1~N$\cdot$s/m and 0.15~N$\cdot$m$\cdot$s/rad, respectively. Joint friction loss is set to 1~N for sliding joints and 0.08~N$\cdot$m for rotational joints as a base value, with additional passive friction applied to selected horizontal hinges for gravity compensation. Collision filtering disables self-collision between parts of the same object while retaining robot--object contacts with movable parts.

\begin{table}[htbp]
    \centering
    \footnotesize
    \setlength{\tabcolsep}{5pt}
    \begin{tabular}{@{}lc@{}}
        \toprule
        Parameter & Configuration \\
        \midrule
        Simulator & MuJoCo 3.10.0 \\
        Physics timestep & $1/600$ s \\
        Control frequency & 15 Hz \\
        Integrator & implicitfast \\
        Solver & Newton (60 iterations) \\
        Gravity & $(0,0,-9.81)$ m/s$^2$ \\
        Object-side friction & $[1.2,0.005,0.0001]$ \\
        Sliding joint damping & 1 N$\cdot$s/m \\
        Rotational joint damping & 0.15 N$\cdot$m$\cdot$s/rad \\
        Joint stiffness & 0 \\
        \bottomrule
    \end{tabular}
    \caption{Key MuJoCo simulation settings used in robot interaction demonstrations.}
    \label{tab:simulation_config}
\end{table}

Object bases are fixed, and joints other than the one being
manipulated are held at their initial positions. MuJoCo
represents each mesh geom by its convex hull, which fills the
cavity of concave bodies such as cabinet frames; for fixed
bodies whose hull overlaps the swept volume of a child part,
we therefore disable collision and keep only the visual mesh.

Predicted density is converted to SI units and, together with
the generated geometry, determines the mass and inertia of
every rigid body. Young's modulus and Poisson's ratio
parameterize elastic deformation and do not enter a rigid-body
solver; they are exported with each asset for use in
deformable-body simulators. Contact friction and joint damping
are held at the values in Table~\ref{tab:simulation_config}
for all objects, so that differences in interaction outcomes are attributable to geometry, kinematic structure, and mass distribution.

\section{Details of Evaluation Metrics}
\label{app:metrics}

\paragraph{Geometry and appearance.}
Following the common protocol, we report novel-view RGB PSNR, Chamfer distance
(CD), and shape F-score. For CD and F-score, predicted and reference rest-pose
meshes are independently centered and normalized by their longest
bounding-box side. We sample 100k surface points from each mesh and report
symmetric Chamfer distance and F-score at the fixed distance threshold used
throughout the benchmark. RGB PSNR is averaged over the same set of rendered
novel views for all methods.

\paragraph{Physical attributes.}
We follow the PhysX-Anything~\cite{cao2025physx} evaluation protocol for physical attributes.
Absolute scale measures object-scale error. Material, affordance, and
description are evaluated as rendered property maps and reported using PSNR.
We additionally report the VLM-based kinematic score used by the benchmark,
which evaluates the similarity of the generated articulated motion to the
reference motion. We independently conduct VLM-based evaluation for each comparison table.

\paragraph{Missing predictions.}
To avoid favoring methods that fail to produce outputs on difficult examples,
we compute the metrics over the complete evaluation set rather
than over valid predictions only. For a failed geometry prediction, its
F-score is set to zero. For CD, we construct a failure surrogate by uniformly
sampling points inside the axis-aligned bounding box of the ground-truth
object and computing CD to the ground-truth surface point set under the same
normalization; the resulting value is included in the average as usual.
For missing rendered outputs, RGB, material, affordance, and description PSNR
are set to $0$~dB. All reported means therefore include failed objects with
these predefined penalties.

\paragraph{3D part layout.}
We evaluate the 3D part layout predicted by round~1 on the full test set.
Since predicted and ground-truth parts form unordered sets, we first compute
the pairwise 3D box IoU matrix. For \emph{BBox IoU}, Hungarian matching is
used to maximize the total IoU between predicted and ground-truth boxes; the
matched IoUs are summed and normalized by the number of ground-truth parts,
such that unmatched ground-truth parts contribute zero.

We additionally report two complementary F-score protocols. For $F@\tau$,
precision and recall independently test whether each predicted and
ground-truth box has any counterpart with IoU $\geq\tau$, allowing multiple
predictions to match the same part. In contrast, $1{:}1\,F@\tau$ first fixes
the Hungarian one-to-one assignment and counts only matched pairs whose IoU
exceeds $\tau$, thereby more strongly penalizing duplicated and unmatched
predictions. We report $F@0.25$, $F@0.50$, and $1{:}1\,F$ at multiple IoU
thresholds. All metrics are computed per object and macro-averaged over the
complete test set, with failed cases assigned zero.

\paragraph{2D part grounding.}
We further evaluate whether the predicted visible-part boxes provide reliable
image-space grounding for automatic part segmentation. Predicted 2D boxes are
used to prompt SAM3, and the resulting masks are compared with ground-truth
part masks using mask IoU and mask F-score. This evaluation isolates the
quality of image grounding used by the fully automatic variant of our pipeline.

\begin{table}[t]
    \centering
    \small
    \setlength{\tabcolsep}{6pt}
    \begin{tabular}{@{}lcc@{}}
        \toprule
        Method & Joint F1 (\%)$\uparrow$ & Type Acc. (\%)$\uparrow$ \\
        \midrule
        URDFormer                      & 0.38  & 0.06  \\
        URDF-Anything+                 & 10.12 & 9.11  \\
        Articulate-Anything            & 31.89 & 29.26 \\
        PAct (SAM3 masks)         & 19.14 & 21.80 \\
        PAct (GT masks)                & 25.24 & 21.58 \\
        PhysX-Anything                 & 40.19 & 38.37 \\
        \textbf{\method{}}             & \textbf{45.89} & \textbf{42.45} \\
        \bottomrule
    \end{tabular}
    \caption{
    Articulated-structure prediction accuracy on the 1,310-object cohort (1,279 GT articulated groups).
    Both metrics are object-macro averages, and Type
    Accuracy counts unmatched groups as incorrect.
    }
    \label{tab:articulation_main}
\end{table}

\begin{table}[t]
    \centering
    \scriptsize
    \setlength{\tabcolsep}{2.5pt}
    \renewcommand{\arraystretch}{1.08}
    \resizebox{\columnwidth}{!}{
    \begin{tabular}{@{}lcccc@{}}
        \toprule
        & \shortstack{Articulate-\\Anything}
        & \shortstack{PAct\\(GT)}
        & \shortstack{PhysX-\\Anything}
        & \method{} \\
        \midrule
        \multicolumn{5}{@{}l}{\textit{(a) Joint-parameter error$\downarrow$}} \\
        Rot. Axis ($^\circ$)
        & 8.61 & 9.87 & \textbf{4.11} & 4.27 \\
        Slide Axis ($^\circ$)
        & 1.86 & 10.18 & \textbf{0.11} & 0.77 \\
        Pivot (/diag)
        & 0.1052 & 0.0606 & \textbf{0.0433} & 0.0462 \\
        Rot. Limit ($^\circ$)
        & 71.06 & 40.17 & \textbf{23.34} & 25.93 \\
        Slide Limit (/diag)
        & 0.0970 & 0.0330 & 0.0193 & \textbf{0.0166} \\
        \midrule
        \multicolumn{5}{@{}l}{\textit{(b) Coverage: valid joints / objects$\uparrow$}} \\
        Rot. Axis
        & 247/164 & 225/128 & 288/215 & \textbf{316/240} \\
        Slide Axis
        & 85/54 & 95/46 & \textbf{141/84} & 126/81 \\
        Pivot
        & 247/164 & 225/128 & 289/214 & \textbf{317/241} \\
        Rot. Limit
        & 236/159 & 205/124 & 250/191 & \textbf{284/218} \\
        Slide Limit
        & 85/54 & 95/46 & \textbf{141/84} & 126/81 \\
        \bottomrule
    \end{tabular}}
    \caption{
    Joint-parameter errors and coverage. 
    (a) Errors are object-macro averages conditional on valid
    matched joints. (b) Number of valid matched joints /
    contributing objects. Pivot and translational-limit errors
    are normalized by the GT object diagonal. URDFormer and URDF-Anything+ are
    omitted due to their limited matching coverage.
    }
    \label{tab:articulation_params}
\end{table}

\section{Additional Articulation Parameter Evaluation}
\label{app:articulation}

\paragraph{Evaluation protocol.}
We evaluate articulation prediction by comparing the predicted kinematic structures with ground-truth (GT) annotations. Since predicted and GT parts are unordered sets and may differ in number, we first establish part correspondences using Hungarian matching based on geometric center distances, with a matching threshold of $0.05$. We then match predicted and GT articulated groups based on their child-part correspondences, accepting group matches with a child-set F1 score of at least $0.5$. 

We evaluate the following methods: URDFormer~\cite{chen2024urdformer}, URDF-Anything+~\cite{wu2026urdf}, Articulate-Anything~\cite{le2024articulate}, PAct with GT and SAM3 masks~\cite{liu2026pact}, PhysX-Anything~\cite{cao2025physx}, and \method. The SAM3-mask and GT-mask settings of \method share identical articulation predictions, as the choice of masks only affects the downstream part-generation stage. All methods are evaluated on the 1,310-object cohort, containing 1,279 GT articulated groups. Failed generations are retained as empty predictions and contribute false negatives to joint detection and type evaluation. 

\paragraph{Articulation metrics.}
We report joint detection F1 and joint type accuracy to evaluate the recovery of articulated structures. Joint detection F1 measures the correspondence between predicted and GT articulated groups, while type accuracy evaluates the classification of joint types. Unmatched or incorrectly typed GT joints are counted as incorrect in the all-GT type accuracy.

For matched, type-compatible joints, we additionally evaluate continuous motion parameters. Rotational and prismatic axes are evaluated using sign-invariant angular errors. For revolute joints, pivot error is measured as the shortest distance between the predicted and GT joint axes, avoiding ambiguity along the rotation axis itself. We report mean absolute errors (MAE) for rotational limits in degrees and translational limits normalized by the GT object diagonal.

\paragraph{Quantitative comparison.}
\Cref{tab:articulation_main} reports joint detection F1 and
all-GT type accuracy on our
evaluation benchmark. \method achieves the highest scores
among all evaluated methods, with a joint F1 of 45.89\%
and a type accuracy of 42.45\%, compared with 40.19\%
and 38.37\% for PhysX-Anything. It also establishes correspondence with more GT articulated groups, with more of these matches receiving correct joint-type predictions.

For a detailed comparison of continuous joint parameters,
we report PAct, Articulate-Anything, PhysX-Anything, and
\method in \cref{tab:articulation_params}. URDFormer and
URDF-Anything+ are omitted due to their limited matching
coverage. PhysX-Anything achieves lower errors on most
continuous parameters, while \method performs better on
translational limits. However, \method provides higher
coverage for rotational axes, pivots, and rotational limits,
whereas PhysX-Anything covers more prismatic joints.
Overall, \method demonstrates stronger structural recovery,
while the two methods exhibit complementary strengths in
continuous joint-parameter accuracy and coverage. 

\section{Additional Numerical Physical Property Evaluation}
\label{app:physical}

\begin{table}[t]
    \centering
    \footnotesize
    \setlength{\tabcolsep}{4pt}
    \begin{tabular}{@{}lccc@{}}
        \toprule
        \multirow{2}{*}{\textbf{Method}}
        & Density$\downarrow$
        & Young's Modulus$\downarrow$
        & Poisson's \\
        & (g/cm$^3$)
        & (GPa)
        & Ratio$\downarrow$ \\
        \midrule
        PhysX-Anything
        & \textbf{0.87}
        & 26.36
        & 0.01691 \\
        \textbf{\method}
        & 0.89
        & \textbf{25.97}
        & \textbf{0.01646} \\
        \bottomrule
    \end{tabular}
    \caption{
    Direct numerical evaluation of physical-property prediction
    on the 1,310-object cohort. Lower values indicate
    smaller errors. Results are computed over valid matched parts
    using object-macro aggregation.
    }
    \label{tab:physical_property_mae}
\end{table}

\begin{table}[t]
    \centering
    \footnotesize
    \setlength{\tabcolsep}{4pt}
    \begin{tabular}{@{}lccc@{}}
        \toprule
        \multirow{2}{*}{\textbf{Method}}
        & \multirow{2}{*}{Density}
        & Young's
        & Poisson's \\
        & & Modulus & Ratio \\
        \midrule
        PhysX-Anything
        & 2934 / 1117
        & 2944 / 1121
        & 2944 / 1121 \\
        \textbf{\method}
        & \textbf{3594 / 1206}
        & \textbf{3608 / 1213}
        & \textbf{3608 / 1213} \\
        \bottomrule
    \end{tabular}
    \caption{
    Coverage of numerical physical-property evaluation on the
    1,310-object cohort. Each entry reports valid matched
    parts / contributing objects.
    }
    \label{tab:physical_property_coverage}
\end{table}

\paragraph{Evaluation protocol.}
In addition to the rendered physical-attribute metrics reported in the main paper, we directly evaluate the numerical accuracy of predicted physical properties. This evaluation measures agreement between predicted part-level properties and their corresponding dataset annotations, independently of rendered appearance. Since predicted and GT parts form unordered sets, we establish part correspondences using the same geometry-based Hungarian matching protocol as in Sec.~\ref{app:articulation}. 
Numerical errors are computed only for matched parts with valid predictions and parseable GT annotations.

\paragraph{Physical property metrics.}
We evaluate three numerical physical properties: density,
Young's modulus, and Poisson's ratio, using mean absolute
error (MAE). Density is measured in $\mathrm{g/cm^3}$,
Young's modulus in GPa, and Poisson's ratio is dimensionless.

\paragraph{Quantitative evaluation.}
We directly evaluate the numerical accuracy of predicted density, Young's modulus, and Poisson's ratio on geometrically matched parts. As shown in \cref{tab:physical_property_mae}, \method achieves lower MAE for Young's modulus and Poisson's ratio, while performing comparably to PhysX-Anything on density. We also report the valid matched-part coverage in \cref{tab:physical_property_coverage}, including the number of contributing objects for each property. \method provides higher coverage of valid matched parts across all three properties, enabling numerical evaluation on more parts and objects.  These results complement the rendered attribute-map metrics by providing a direct evaluation of numerical physical-property prediction. 

\section{More Results}

\paragraph{Additional baseline: PWM-ArtGen.}
We additionally compare \method with PWM-ArtGen~\citep{zheng2026pwm}, a retrieval-based articulated part generation method. PWM-ArtGen supports a limited set of object categories and requires additional ground-truth structural conditions, including visible part masks, rigid-part grouping, and motion-type information. Consequently, it cannot cover our full evaluation benchmark. We therefore conduct a matched comparison on the 174 objects for which both methods successfully generate valid geometry. As shown in \cref{tab:pwm_comparison}, \method achieves substantially higher geometric fidelity, together with better articulated-structure recovery and lower errors on most joint parameters. PWM-ArtGen achieves a lower pivot error, but its joint coverage is narrower: it predicts only revolute and prismatic joints in this evaluation and does not support other dynamic joint types, so its parameter errors are computed over a more restricted set of matched joints. Since PWM-ArtGen generates untextured part meshes without native appearance synthesis, we do not include RGB PSNR comparisons.

\begin{table}[t]
    \centering
    \small
    \setlength{\tabcolsep}{6pt}
    \begin{tabular}{@{}lcc@{}}
        \toprule
        & PWM-ArtGen & \method{} \\
        Metric & (GT-assisted) & (GT masks) \\
        \midrule
        \multicolumn{3}{@{}l}{\textit{(a) Geometry reconstruction}} \\
        F-score$\uparrow$                  & 71.76 & \textbf{85.46} \\
        CD$\downarrow$                     & 78.71 & \textbf{49.55} \\
        \midrule
        \multicolumn{3}{@{}l}{\textit{(b) Articulation}} \\
        Joint F1 (\%)$\uparrow$            & 27.44 & \textbf{42.79} \\
        Type Acc. (\%)$\uparrow$           & 26.23 & \textbf{40.80} \\
        Rot. Axis ($^\circ$)$\downarrow$   & 14.01 & \textbf{7.83} \\
        Slide Axis ($^\circ$)$\downarrow$  & 3.65  & \textbf{0.23} \\
        Pivot (/diag)$\downarrow$          & \textbf{0.0309} & 0.0575 \\
        Rot. Limit ($^\circ$)$\downarrow$  & 38.26 & \textbf{30.27} \\
        Slide Limit (/diag)$\downarrow$    & 0.0339 & \textbf{0.0262} \\
        \bottomrule
    \end{tabular}
    \caption{
    Matched comparison with PWM-ArtGen on the 174 objects for which
    both methods produce valid geometry.
    Articulation metrics use object-normalized matching.
    Articulation parameter errors are conditional
    on valid matched joints; pivot and slide-limit errors are
    normalized by the GT object diagonal.
    }
    \label{tab:pwm_comparison}
\end{table}
\paragraph{Dataset-wise breakdown of Tab. 2.}
\Cref{tab:main_results_breakdown} provides the PhysXNet and Mobility
breakdown of the overall comparison reported in the main paper.
The same overall trend holds across both subsets: \method consistently
provides stronger geometric reconstruction, while maintaining competitive
physical-attribute and kinematic prediction. In particular, the geometry
advantage is preserved on both PhysXNet and Mobility, indicating that the
improvement is not driven by a single data source. The automatically grounded
SAM3 variant also remains close to the ground-truth-mask setting on both
subsets, further confirming the robustness of our downstream part synthesis
to predicted part masks.

\begin{table*}[t]
    \centering
    \footnotesize
    \setlength{\tabcolsep}{3.2pt}
    \resizebox{\textwidth}{!}{
    \begin{tabular}{@{}lccc|ccccc@{}}
        \toprule
        & \multicolumn{3}{c|}{\textbf{Geometry}}
        & \multicolumn{5}{c}{\textbf{Physical \& Articulation Attributes}}\\
        \cmidrule(lr){2-4}
        \cmidrule(lr){5-9}
        \textbf{Method}
        & F-score$\uparrow$
        & CD$\downarrow$
        & PSNR$\uparrow$
        & Abs. Scale$\downarrow$
        & Material$\uparrow$
        & Affordance$\uparrow$
        & Kinematics (VLM)$\uparrow$
        & Description$\uparrow$\\
        \midrule

        \multicolumn{9}{l}{\textit{PhysXNet: 955 objects}}\\

        URDFormer
        & 13.48 & 350.70 & 7.53
        & -- & -- & -- & 0.18 & --\\

        URDF-Anything+
        & 24.44 & 294.21 & --
        & -- & -- & -- & 0.42 & --\\

        Articulate-Anything
        & 30.19 & 239.50 & 11.90
        & -- & -- & -- & 0.37 & --\\

        PAct (SAM3 masks)
        & 79.60 & 70.04 & 14.95
        & -- & -- & -- & 0.65 & --\\

        PAct
        & 83.12 & 62.32 & 15.23
        & -- & -- & -- & \textbf{0.75} & --\\

        PhysX-Anything
        & 72.87 & 80.67 & 15.13
        & 10.92 & 12.31 & 13.78 & 0.70 & \textbf{16.76}\\

        \method{} (SAM3 masks)
        & 85.25 & \textbf{50.01} & \textbf{15.30}
        & \textbf{9.86} & \textbf{12.58} & \textbf{13.87} & 0.68 & 16.28\\

        \textbf{\method}
        & \textbf{85.27} & \textbf{50.01} & \textbf{15.30}
        & \textbf{9.86} & \textbf{12.58} & \textbf{13.87} & 0.74 & 16.29\\

        \midrule

        \multicolumn{9}{l}{\textit{Mobility: 355 objects}}\\

        URDFormer
        & 17.69 & 341.06 & 7.69
        & -- & -- & -- & 0.21 & --\\

        URDF-Anything+
        & 28.38 & 281.75 & --
        & -- & -- & -- & 0.38 & --\\

        Articulate-Anything
        & 38.20 & 227.95 & 13.01
        & -- & -- & -- & 0.64 & --\\

        PAct (SAM3 masks)
        & 73.18 & 87.15 & 15.16
        & -- & -- & -- & 0.63 & --\\

        PAct
        & 74.02 & 85.13 & \textbf{15.25}
        & -- & -- & -- & 0.65 & --\\

        PhysX-Anything
        & 72.13 & 85.88 & 15.03
        & 7.19 & \textbf{12.89} & 13.59
        & \textbf{0.70} & \textbf{18.59}\\

        \method{} (SAM3 masks)
        & \textbf{76.32} & \textbf{71.08} & 14.17
        & \textbf{5.73} & 12.87 & \textbf{13.61} & 0.61 & 17.18\\

        \textbf{\method}
        & \textbf{76.32} & 71.31 & 14.18
        & \textbf{5.73} & 12.86 & \textbf{13.61} & 0.67 & 17.17\\

        \bottomrule
    \end{tabular}}    
    \caption{
    Detailed quantitative comparison on PhysXNet and Mobility.
    }
    \label{tab:main_results_breakdown}
\end{table*}

\paragraph{Output capabilities of compared methods.}
The compared methods differ in the scope of their generated asset
representations. URDFormer, URDF-Anything+, Articulate-Anything, and PAct
primarily focus on articulated geometry and kinematic structure, and do not
predict the complete set of physical attributes evaluated in our benchmark.
Accordingly, metrics such as absolute scale, material, affordance, and
physical description are not applicable to these methods.
PhysX-Anything and \method instead generate a more complete simulation-ready
representation that includes geometry, articulation, and physical properties.

\begin{table*}[htbp]
    \centering
    \small
    \setlength{\tabcolsep}{3.2pt}
    \resizebox{0.98\textwidth}{!}{
    \begin{tabular}{@{}lccc|ccccc@{}}
        \toprule
        & \multicolumn{3}{c|}{\textbf{Geometry}}
        & \multicolumn{5}{c}{\textbf{Physical \& Articulation Attributes}}\\
        \cmidrule(lr){2-4}\cmidrule(lr){5-9}
        Training objects
        & F-score$\uparrow$
        & CD$\downarrow$
        & RGB PSNR$\uparrow$
        & Abs. Scale$\downarrow$
        & Material PSNR$\uparrow$
        & Affordance PSNR$\uparrow$
        & Kinematics (VLM)$\uparrow$
        & Description PSNR$\uparrow$\\
        \midrule

        $30\%$
        & 63.62
        & 94.11
        & 11.79
        & 8.78
        & 10.03
        & 11.43
        & 0.40
        & 14.12\\

        $60\%$
        & 78.32
        & 64.99
        & 13.52
        & 9.49
        & 11.32
        & 12.59
        & 0.68
        & 14.96\\

        $\mathbf{100\%}$
        & \textbf{82.95}
        & \textbf{56.23}
        & \textbf{14.92}
        & \textbf{8.73}
        & \textbf{12.66}
        & \textbf{13.81}
        & \textbf{0.91}
        & \textbf{16.52}\\

        \bottomrule
    \end{tabular}}    
    \caption{
    Scaling with the number of training objects, evaluated on the fixed
    435-object subset. 
    }
    \label{tab:data_scaling}
\end{table*}
\paragraph{Detailed results of data scaling.}
\Cref{tab:data_scaling} reports the raw evaluation metrics
corresponding to the data-scaling experiment in Sec. 4.4 in the main paper.
All variants are evaluated on the 435-object subset,
using nested training subsets containing 30\%, 60\%, and 100\%
of the available training objects. The results show consistent
improvements in geometric reconstruction as the training set
grows. In particular, increasing the training data from
60\% to 100\% further improves all geometry metrics and most
physical-attribute metrics, supporting the continued benefits
of scaling the training data.

\paragraph{Qualitative comparison for ablation.}
\begin{figure*}[htbp]
    \centering
    \includegraphics[width=0.95\linewidth]{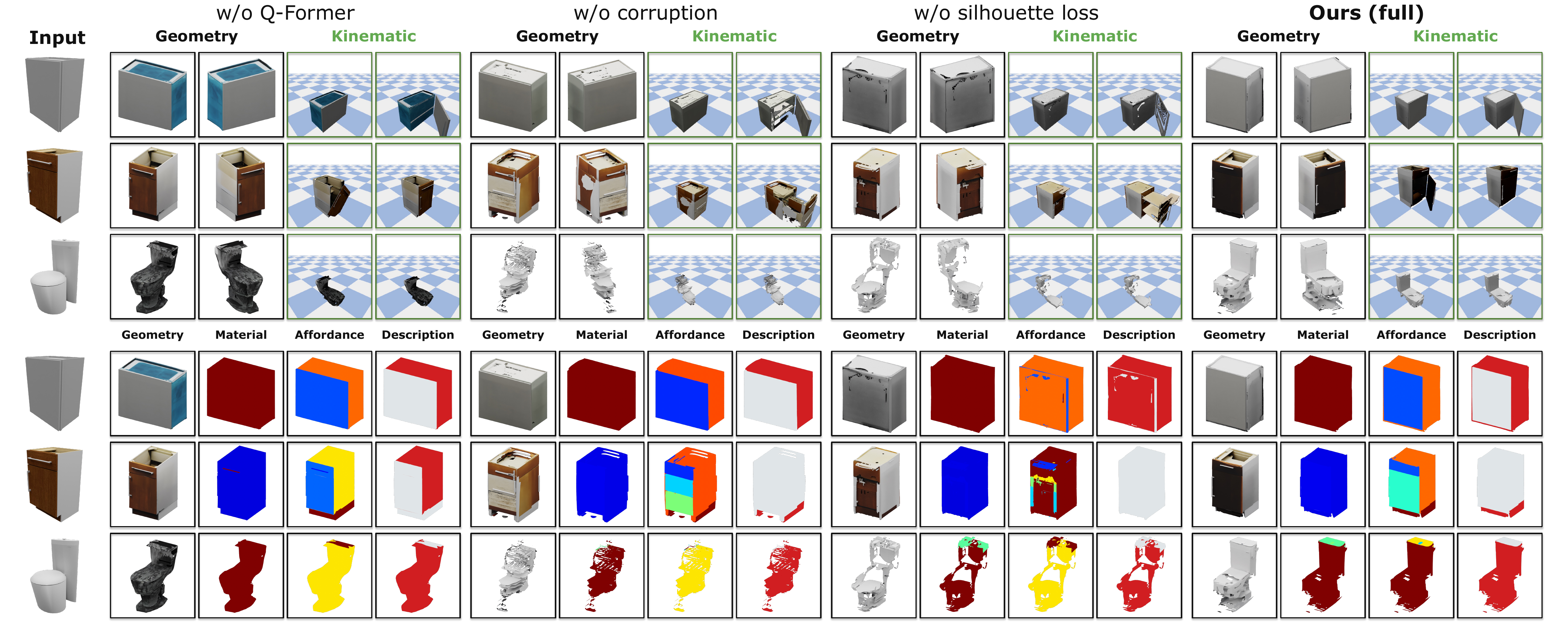}
    \caption{\textbf{Qualitative ablation of the main design components.}
For each variant, we visualize reconstructed geometry, articulated motion,
and the predicted material, affordance, and description.}
    \label{fig:qualitative_ablation}
\end{figure*}

We provide additional qualitative comparisons of the main
design components in \cref{fig:qualitative_ablation}.
Across three representative objects, we visualize reconstructed
geometry, articulated configurations, and the corresponding
material, affordance, and description maps. Removing the
Q-Former or structural-context corruption leads to less reliable
geometry and articulated configurations, while removing
silhouette supervision introduces visible geometric artifacts.
The full model produces more coherent geometry and articulation,
together with more consistent physical-attribute predictions.

\begin{figure*}[t]
    \centering
    \includegraphics[width=\textwidth]{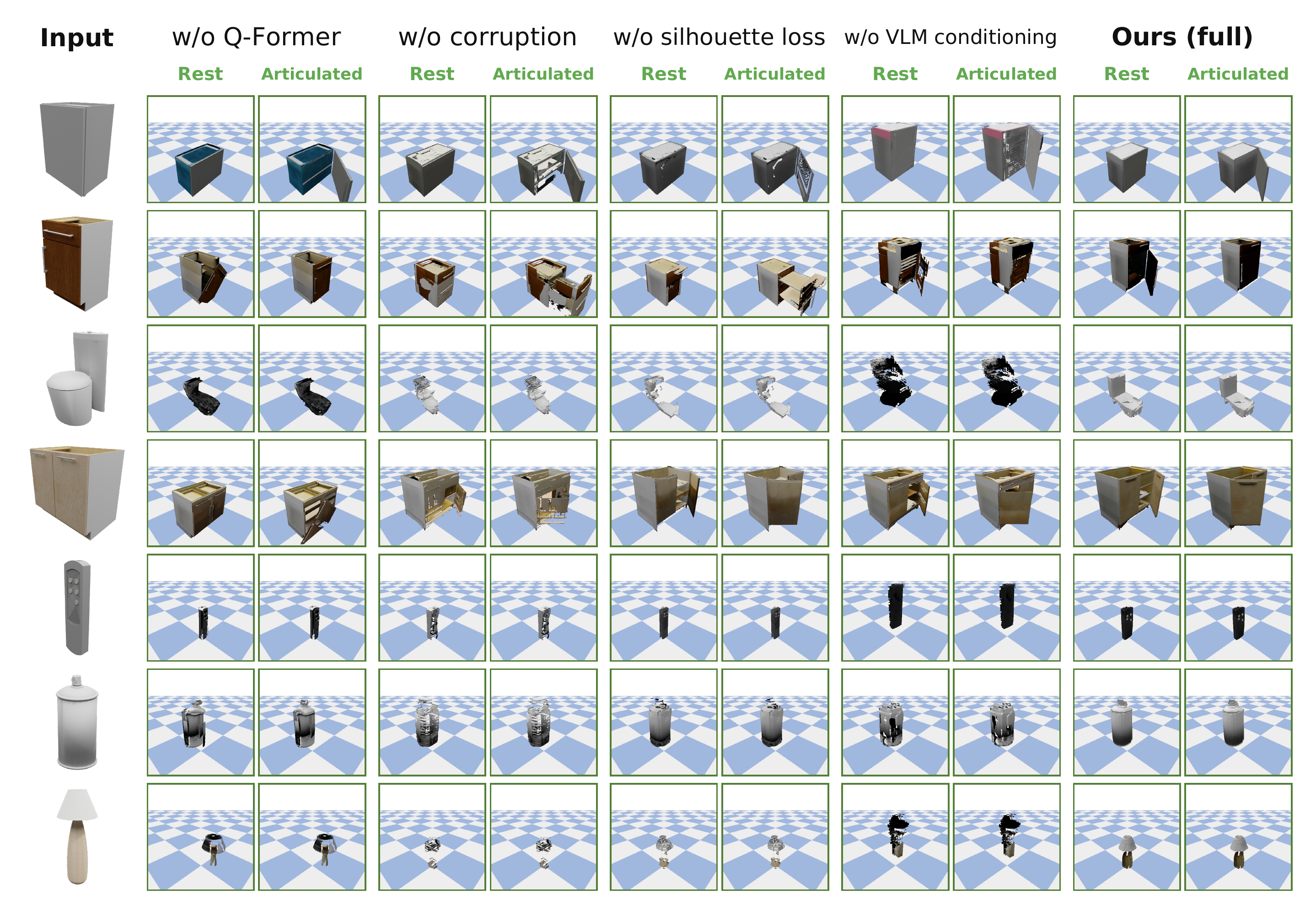}
    \caption{
    \textbf{Qualitative geometry comparison across ablation
    variants.}
    Seven objects are shown, with input images
    in the leftmost column. The remaining columns compare
    w/o Q-Former, w/o corruption,
    w/o silhouette loss, w/o VLM conditioning, and the full model.
    For each variant, we visualize the reconstructed geometry
    in resting and articulated configurations.
    }
    \label{fig:qualitative_geometry_ablation}
\end{figure*}

We further investigate the role of VLM conditioning through
qualitative comparisons in
\cref{fig:qualitative_geometry_ablation}. Each variant is
visualized in both resting and articulated configurations.
Removing VLM conditioning while retaining the Q-Former
and DINOv3 image features leads to degraded geometry
reconstruction, highlighting the importance of structured
contextual representations beyond image features alone.
The comparison also illustrates the effects of removing
the Q-Former and visual-grounding components across diverse
object categories.

\begin{figure*}[t]
    \centering
    \includegraphics[width=\textwidth]{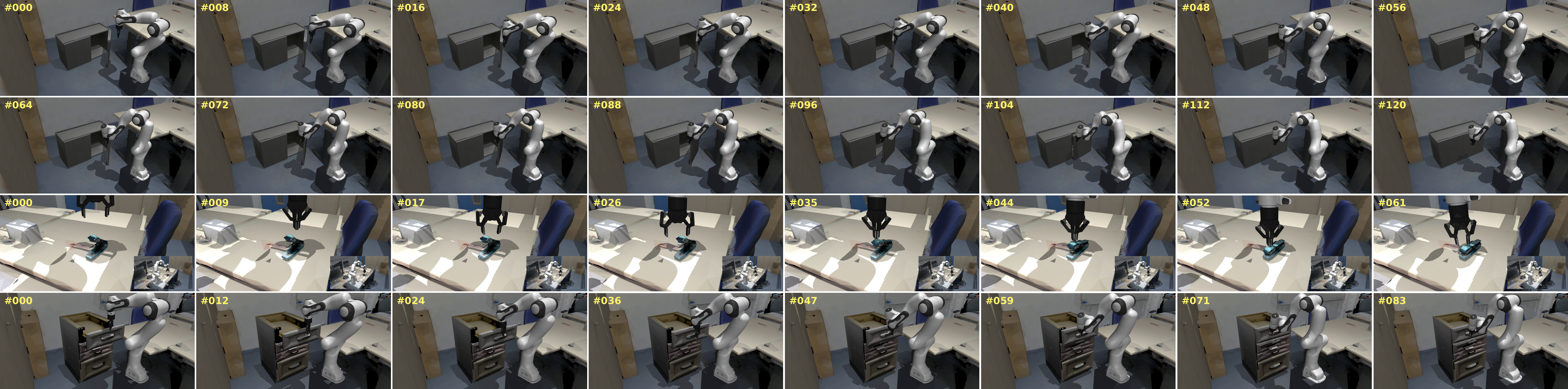}
    \caption{
    Contact-driven manipulation of \method-generated
    articulated assets by a $\pi_{0.5}$-controlled Franka Panda
    equipped with a Robotiq 2F-85 gripper.
    The sequences show closing a cabinet door (top two rows),
    pressing down a stapler lid (third row), and pushing a drawer
    back into its cabinet (bottom row).
    We uniformly sample 16, 8, and 8 frames from the corresponding
    complete recorded rollouts, respectively, including their
    initial and final states. 
    Yellow labels indicate the original video frame indices at
    15 fps. 
    }
    \label{fig:contact_interaction_sequence}
\end{figure*}

\paragraph{Contact and interaction sequences on generated assets.}
We further demonstrate contact-driven manipulation using
\method-generated articulated assets in MuJoCo. A $\pi_{0.5}$-controlled~\cite{intelligence2025pi}
Franka Panda robot equipped with a Robotiq 2F-85 gripper interacts
with a wall cabinet, a stapler, and a storage cabinet with drawers.
As shown in \cref{fig:contact_interaction_sequence}, the robot
closes a cabinet door, presses down a stapler lid, and pushes a
drawer back into its cabinet. These sequences illustrate how the
generated geometry and articulation parameters support
robot--object interaction, with object motion arising from
physical contact rather than direct joint actuation.

\begin{figure*}[htbp]
    \centering
    \includegraphics[width=0.66\textwidth]{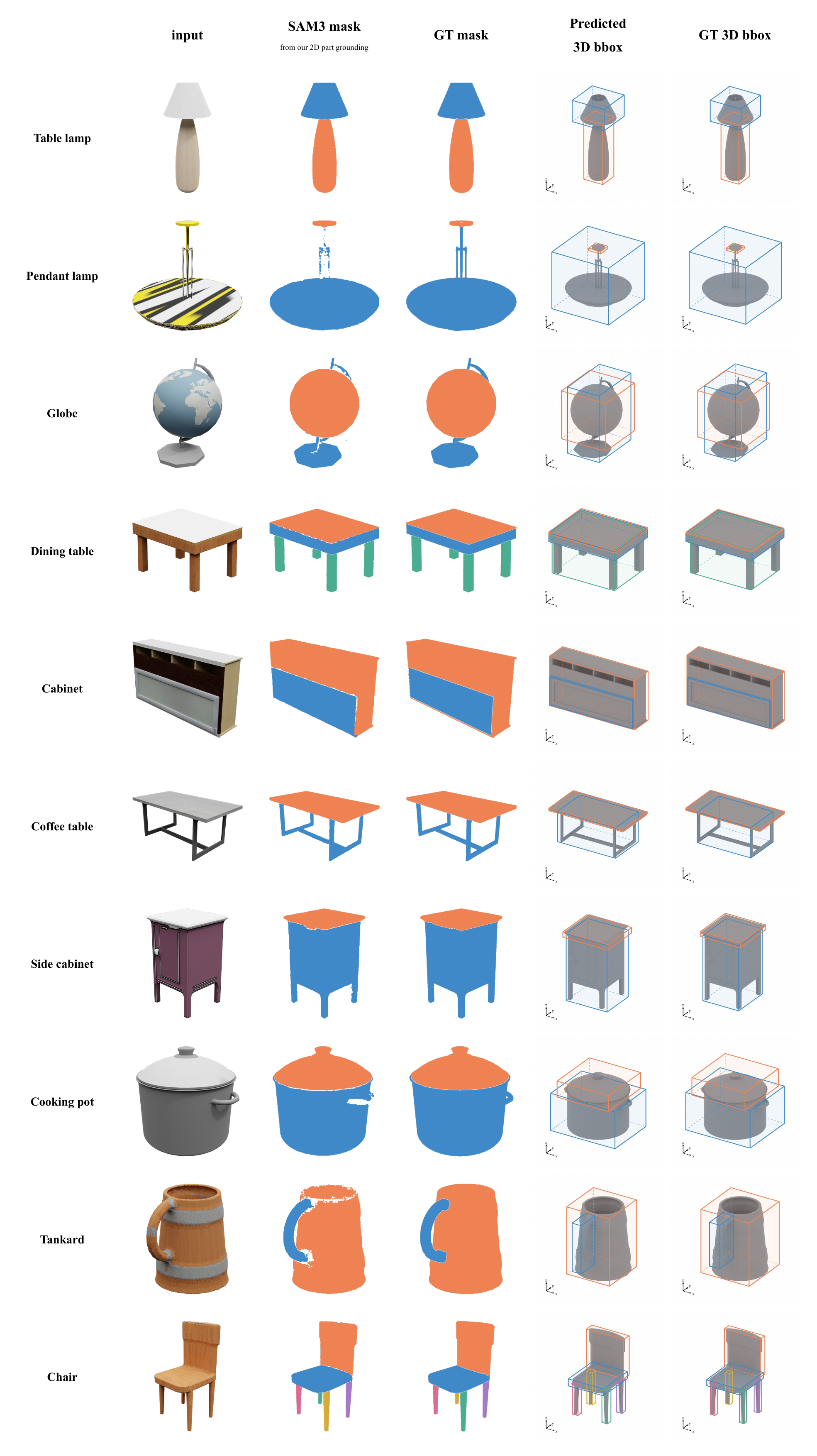}
    \caption{
    \textbf{Qualitative visualization of 2D part grounding and 3D part-layout
    prediction.}
    From left to right, we show the input image, SAM3 masks prompted by our
    predicted 2D visible-part boxes, ground-truth visible-part masks, predicted
    3D part bounding boxes, and ground-truth 3D part bounding boxes.
    }
    \label{fig:part_grounding_qualitative}
\end{figure*}

\paragraph{Qualitative part grounding and spatial layout.}
\Cref{fig:part_grounding_qualitative} provides additional qualitative results
for the spatial predictions produced by Stage~1. Across diverse object
categories, the SAM3 masks prompted by our predicted visible-part boxes
closely follow the ground-truth part segmentation, while the predicted 3D
bounding boxes capture the part decomposition and spatial arrangement of the
reference objects. These examples complement the quantitative results, illustrating that our structured prediction stage provides consistent grounding in both image and 3D object
space.

\section{Limitations and Future Work}

First, the end-to-end generation efficiency of \method is constrained by
the downstream OmniPart generator~\cite{yang2025omnipart}, which
runs as a separate pretrained module. Future work could explore efficient 3D flow models better tailored to VLM-based pipelines, toward more unified and efficient
articulated asset generation.

The articulation parameters are also predicted purely from
single-view visual observations and dataset annotations, with no
physical interaction involved at the prediction stage.
Incorporating interaction feedback into the prediction itself is
a natural next step.
% \clearpage
% {
%     \small
%     \bibliographystyle{ieeenat_fullname}
%     \bibliography{main}
% }

\end{document}